\documentclass{article}

\usepackage{arxiv}

\usepackage[utf8]{inputenc}
\usepackage[T1]{fontenc}

\usepackage{microtype}
\usepackage{amsmath,amssymb}
\usepackage{graphicx,xcolor,booktabs,array,multirow,adjustbox,pifont}
\usepackage{caption}
\usepackage[round,authoryear]{natbib}
\usepackage{hyperref}
\definecolor{ink}{HTML}{1C445A}
\hypersetup{colorlinks=true,linkcolor=ink,citecolor=ink,urlcolor=ink,
  pdftitle={Region-Weighted Full-Volume 3D Regression for Medical Image Translation Across Contrast, Modality, and Sequence},
  pdfauthor={Shao-Yang Hung, Chia Hsuan Chang, Zolnamar Dorjsembe, Furen Xiao},
  pdfkeywords={Medical image translation, image synthesis, regression, region-weighted loss, synthetic CT, contrast-enhanced MRI, FLAIR, diffusion models, flow matching.}}
\newcommand{\doi}[1]{doi: \href{https://doi.org/#1}{\nolinkurl{#1}}}
\newcommand{\cmark}{\ding{51}}
\newcommand{\xmark}{\ding{55}}

\newcommand{\ppv}{\ensuremath{^{**}}}
\newcommand{\pppv}{\ensuremath{^{***}}}
\newcommand{\figureref}[1]{Figure~\ref{#1}}
\newcommand{\tableref}[1]{Table~\ref{#1}}
\newcommand{\sectionref}[1]{Section~\ref{#1}}
\newcommand{\appendixref}[1]{Appendix~\ref{#1}}
\newcommand{\equationref}[1]{Equation~\eqref{#1}}
\newcommand{\equationpair}[2]{Equations~\eqref{#1} and~\eqref{#2}}
\newcommand{\email}[1]{\href{mailto:#1}{\texttt{#1}}}

\renewcommand{\shorttitle}{Region-Weighted 3D Regression for Medical Image Translation}
\title{Region-Weighted Full-Volume 3D Regression\\
for Medical Image Translation\\
Across Contrast, Modality, and Sequence}
\author{
  {\large\bfseries Shao-Yang Hung$^{1}$\quad Chia Hsuan Chang$^{2}$\quad
  Zolnamar Dorjsembe$^{3,4}$\quad Furen Xiao$^{1,4}$}\\[6pt]
  $^{1}$College of Medicine, National Taiwan University, Taipei, Taiwan\\
  $^{2}$Department of Artificial Intelligence and Computer Engineering,\\
  National Chin-Yi University of Technology, Taichung, Taiwan\\
  $^{3}$Department of Computer Science and Information Engineering,\\
  National Taiwan University of Science and Technology, Taipei, Taiwan\\
  $^{4}$Institute of Medical Device and Imaging, National Taiwan University, Taipei, Taiwan\\[5pt]
  \small\email{b14401056@ntu.edu.tw}\quad\email{3b341027@gm.student.ncut.edu.tw}\\
  \small\email{d11115806@mail.ntust.edu.tw}, \email{r12458015@ntu.edu.tw}\quad
  \email{fxiao@ntu.edu.tw}}
\date{}
\begin{document}
\maketitle

\begin{abstract}
\noindent
Despite recent advances in medical image translation, achieving consistent performance across different imaging tasks and anatomical regions remains a major challenge. While diffusion models have become a leading approach to medical image synthesis, we investigate whether a single, simpler framework can achieve better synthesis accuracy and downstream segmentation performance across diverse medical image translation tasks without task-specific modifications. We propose a region-weighted 3D framework for medical image translation, designed to accommodate diverse translation tasks, including contrast, modality, and sequence translation. Experiments on seven test sets from four datasets covering five anatomical regions demonstrate consistent improvements over three diffusion- and flow-based baselines. Our method achieves a PSNR of 27.2 versus 25.1 dB for contrast synthesis and reduces CT synthesis MAE from 97 to 77 HU for the brain, from 106 to 74 HU for the pelvis, and from 159--195 to 126--147 HU for the head and neck, thorax, and abdomen. Beyond image synthesis accuracy, our method also improves downstream segmentation performance. White matter hyperintensity segmentation using synthetic FLAIR achieves a Dice score of 0.51 versus 0.36 (real FLAIR: 0.79) on 110 test cases. Brain tumour segmentation trained solely on synthetic images achieves a Dice score of 0.54 versus 0.38 (real T1CE: 0.65). These findings demonstrate that a single, simpler framework outperformed the three diffusion and flow baselines we evaluated across diverse medical image translation tasks while better preserving information relevant to downstream segmentation, reducing the need for complex and task-specific model designs. Code is available at \url{https://github.com/NTUmdi-IMDL/W4}.

\end{abstract}


\section{Introduction}

In many clinical settings, acquiring a particular image is limited by cost, scan time, or the condition of the patient. Contrast-enhanced T1-weighted MRI (T1CE) requires a gadolinium-based contrast agent \citep{gulani2017gadolinium}, MR-only radiotherapy needs the electron density of CT to be estimated from MRI \citep{edmund2017review}, and sequences such as FLAIR are often missing because of scan time or differences in protocols \citep{sharma2020missing}. Medical image translation synthesises the missing image from those already acquired. Unlike natural image generation, it must preserve patient-specific anatomy and pathology: an image with good global similarity can still alter lesion signal, omit structures, or add spurious ones, and such errors affect both clinical reading and automated analysis.

Diffusion and flow models are now widely used for 3D medical image translation. Med-DDPM denoises in image space \citep{dorjsembe2024conditional} and VolDiT generates in a latent space \citep{seyfarth2026voldit}; their iterative sampling is costly in 3D. Flow models shorten the sampling path \citep{yazdani2025flow}, and latent encoders reduce cost further, at the price of additional components and training settings. A learned image distribution also does not guarantee a faithful reconstruction of the individual patient: generative models can create or omit structures in ways that pixel-wise and global metrics do not capture \citep{kim2024tackling,bhadra2021hallucinations}. In our experiments, the FLAIR synthesised by the one-step flow model JiR \citep{mei2026timematters} contained lesions so faint that a segmentation model detected almost none. The JiR authors themselves argued that a complex iterative process is not necessary for high-quality medical image translation \citep{mei2026timematters}, which raises the question of whether a simpler regression framework is sufficient when the source image already carries the anatomy and pathology.

Direct regression synthesises the target in a single deterministic forward pass, without a noise schedule or sampling steps, and its feasibility was established early for MRI-to-CT synthesis \citep{han2017mr}. Trained with squared error, however, it estimates the conditional mean: normal tissue dominates the loss, small pathological structures contribute little, and uncertain local structures are smoothed. Weighting lesions with tumour masks improves their reconstruction \citep{chen2023synthesizing,ibarra2025comparing}, but it requires annotations and does not transfer between tasks whose structures of interest differ.

\begin{figure}[!htbp]
\centering
\includegraphics[width=\linewidth]{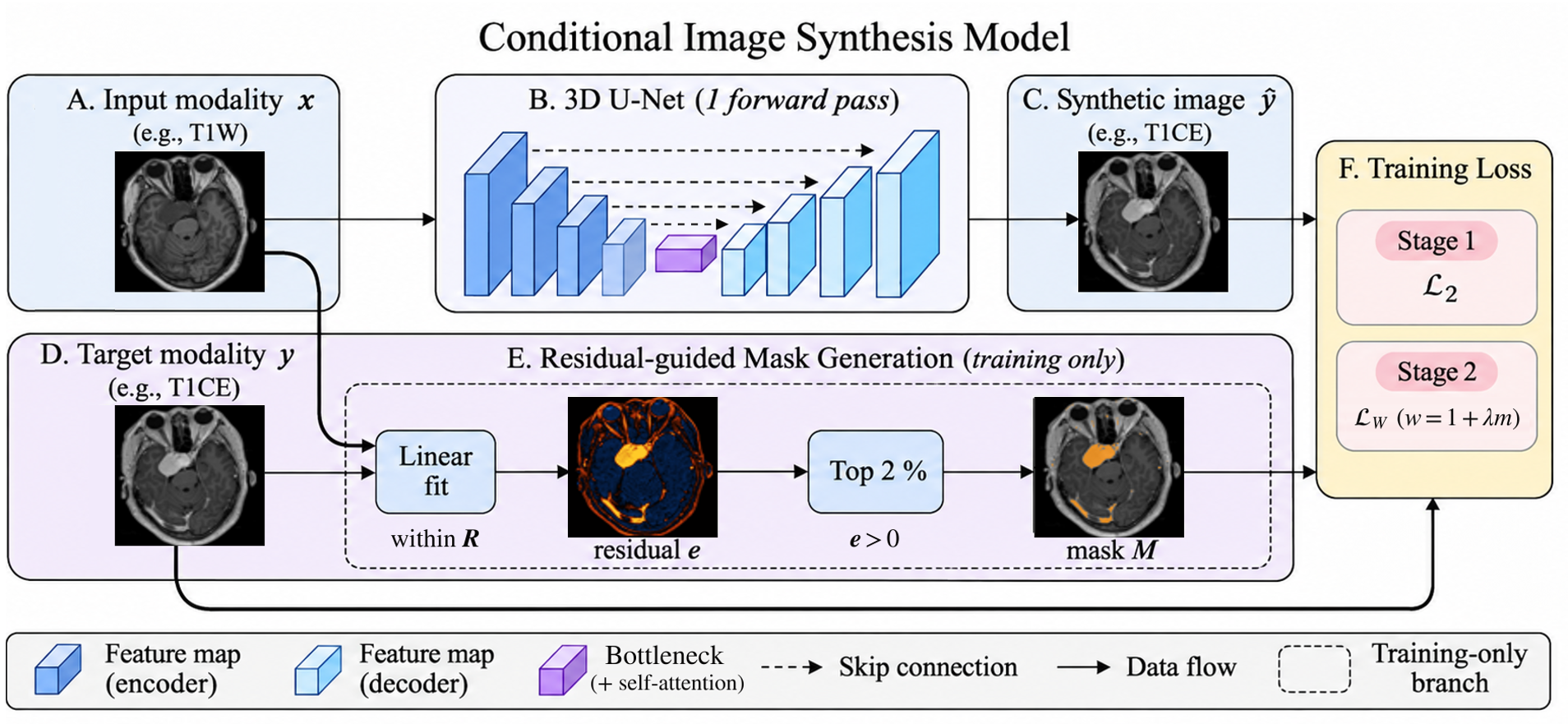}
\caption{Overview of W4. (A--C) Inference: a single forward pass of a 3D U-Net maps the source $x$ to $\hat{y}$; the bottleneck holds the only self-attention block. (D--E, training only) A least-squares linear fit of $y$ on $x$ within $R$ gives the residual $e$ (\equationpair{eq:fit}{eq:resid}); the voxels of $R$ at or above the 98th percentile of $e$ with $e > 0$ form $M$ (\equationref{eq:mask}). (F) Training uses $\mathcal{L}_2$ (\equationref{eq:l2}) for the first third of the steps, then the $M$-weighted loss $\mathcal{L}_W$ (\equationpair{eq:weight}{eq:loss}).}\label{fig:arch}
\end{figure}

The structures that make a target modality worth acquiring, such as enhancement on T1CE, bone on CT, and hyperintense lesions on FLAIR, are largely those that a linear intensity mapping from the source cannot predict. The positive residual of such a mapping therefore marks them without annotation, although it also contains normal structures, such as enhancing venous sinuses and dura on T1CE or grey matter on FLAIR (\appendixref{app:weight}). Building on this observation, we propose W4 (\figureref{fig:arch}), a full-volume 3D U-Net regression model whose squared-error loss up-weights the voxels with the largest positive residuals (at or above the 98th percentile) of a per-case linear fit. The weighting is applied only during training, adds no inference cost, and produces a region that can be inspected directly.

Our contributions are as follows. (1) An annotation-free region-weighted loss whose region is computed from the residual of a linear prediction and applies unchanged to contrast, CT, and FLAIR synthesis; in an ablation it reduced the enhancement-region MAE by 11.8\% while changing whole-brain PSNR by only $-0.09$\,dB. (2) A simple model: a single 3D U-Net with 39.8M parameters (about 38\% of JiR) and deterministic single-pass inference, approximately 230 times faster than Med-DDPM (0.59 vs.\ 138\,s per WMH case on the same H200) and, like the one-step baselines, below one second per case. (3) A comparison with three diffusion and flow models on three translation tasks, five anatomical regions, and four datasets, with identical data splits and evaluation code, in which W4 achieves the best image metrics on every task; for example, the brain MRI-to-CT MAE is 77 vs.\ 97\,HU for the best baseline and the pelvic MAE 74 vs.\ 106\,HU. (4) An evaluation in downstream segmentation, where W4 raises the white matter lesion Dice from 0.357 to 0.513 and the Dice of tumour segmentation trained only on synthetic images from 0.379 to 0.540.

\section{Method}

W4 predicts the target in a single forward pass of a regression
network and up-weights voxels that a simple intensity mapping
of the source cannot explain (\figureref{fig:arch}).
Training requires only one precomputed weight mask $M$
per case, derived from the paired images without manual
annotation or an additional network for mask generation.
All tasks share the same method hyperparameters; only
the region of interest $R$ and the number of training
steps vary by dataset.

Let $x$ and $y$ be paired, spatially aligned source and target
images of the same patient, normalised to $[-1,1]$.
Let $\Omega$ denote the input voxel grid, padded to a multiple
of 16 along each axis, and $R \subseteq \Omega$ a region of
interest within the unpadded image.
We learn a deterministic mapping $\hat{y}=f_\theta(x)$
that approximates $y$ without noise input or iterative sampling.

\paragraph{Network.}
W4 adapts the 3D U-Net from our previous work, Med-DDPM
\citep{dorjsembe2024conditional}, from a diffusion-based
denoising network to a direct regression model.
The architecture retains five resolution levels
(64, 64, 128, 192, and 256 channels), four downsampling steps,
one residual block per encoder level, two per decoder level,
and self-attention only in the bottleneck
(residual block, self-attention, residual block),
with 39.8M parameters.
Fixing the time step at $t=0$ makes the time embedding constant
across inputs, acting as a learnable bias in each residual block.
For all tasks, the network predicts the entire target volume
in a single forward pass, without patches, noise input,
or iterative sampling.

\paragraph{Weighted region.}
In paired, registered data, many target intensities are
predictable from the source, whereas a small subset carries
information not readily explained by it, such as enhancing
tissue, bone (low signal on MRI), or hyperintense FLAIR lesions.
These voxels contribute little to the mean squared error due
to their sparsity and can be under-predicted by L2 training
(\equationref{eq:estimand}).
For each training case, we fit a linear mapping from $x$
to $y$ by least squares within $R$ (\emph{linear fit} in
\figureref{fig:arch}), with a variance safeguard:
\begin{equation}\label{eq:fit}
\begin{aligned}
a &= \frac{\operatorname{Cov}_R(x,y)}
{\max\{\operatorname{Var}_R(x),10^{-8}\}}, \\
b &= \bar{y}_R - a\bar{x}_R,
\end{aligned}
\end{equation}
where $\bar{x}_R$ and $\bar{y}_R$ are the mean intensities
within $R$. The residual (\emph{residual $e$} in
\figureref{fig:arch}) is
\begin{equation}\label{eq:resid}
e_v = y_v - (a x_v + b), \qquad v \in R.
\end{equation}
A positive residual indicates a target intensity above the
linear prediction. We select the largest positive residuals
(\emph{top 2\%} and \emph{mask $M$} in \figureref{fig:arch}):
\begin{equation}\label{eq:mask}
M = \{\,v \in R : e_v \geq \tau
\ \text{and}\ e_v > 0\,\}, \qquad
\tau = P_{98}\bigl(\{e_u : u \in R\}\bigr),
\end{equation}
where $P_{98}$ is the 98th percentile, computed by linear
interpolation between order statistics.
This selects approximately 2\% of $R$, subject to ties
and the positivity constraint.
Let $m_v=\mathbf{1}[v\in M]$ denote the binary mask value.
For NTUH, $R$ is the HD-BET brain mask
\citep{isensee2019hdbet} after five binary dilations with
a 6-connected structuring element; for SynthRAD, the
official body mask; and for WMH, the preprocessed head mask.
The same definition of $M$ is applied across tasks,
computed offline once per training case and used only
in the loss.
In practice, $M$ covers enhancing structures
(including normally enhancing venous sinuses and dura)
in T1CE synthesis, almost exclusively bone in CT synthesis,
and periventricular lesions together with much grey matter
in FLAIR synthesis (\appendixref{app:weight}).

\paragraph{Loss.}
Each voxel receives a weight
\begin{equation}\label{eq:weight}
w_v = 1 + \lambda m_v, \qquad \lambda = 4,
\end{equation}
giving a weight of 5 inside $M$ and 1 elsewhere.
The loss is the weighted mean squared error over the
whole volume, including background and padding:
\begin{equation}\label{eq:loss}
\mathcal{L}_W =
\frac{\sum_{v \in \Omega} w_v\,(\hat{y}_v-y_v)^2}
     {\sum_{v \in \Omega} w_v}.
\end{equation}
The denominator, $|\Omega|+\lambda|M|$, keeps the loss
on the scale of unweighted MSE (L2), allowing us to
retain the learning-rate schedule across the loss
transition. Setting $\lambda=0$ recovers
\begin{equation}\label{eq:l2}
\mathcal{L}_2 =
\frac{1}{|\Omega|}
\sum_{v \in \Omega}(\hat{y}_v-y_v)^2.
\end{equation}

\paragraph{What the loss estimates.}
Since $M$ depends on both $x$ and $y$, the weights are
target-dependent and the minimiser of \equationref{eq:loss}
can differ from that of L2.
Let $Z=\sum_{u\in\Omega}w_u$.
For a fixed input $x$ and voxel $v$, the population
optimum is
\begin{equation}\label{eq:estimand-exact}
f_v^{*}(x) =
\frac{\mathbb{E}[w_v y_v/Z \mid x]}
     {\mathbb{E}[w_v/Z \mid x]}.
\end{equation}
Since $Z=|\Omega|+\lambda|M|$ and
$|M|\lesssim 0.02|R|\leq 0.02|\Omega|$,
$Z$ ranges from $|\Omega|$ to approximately
$|\Omega|+0.08|R|$ for $\lambda=4$,
corresponding to at most about 8\% variation when
the selected fraction remains close to 2\%.
Treating $Z$ as constant given $x$ gives
\begin{equation}\label{eq:estimand}
\begin{aligned}
f_v^{*}(x)
&\approx \frac{\mathbb{E}[w_v y_v\mid x]}
                 {\mathbb{E}[w_v\mid x]} \\
&= \mathbb{E}[y_v\mid x]
+ \frac{\lambda\operatorname{Cov}(m_v,y_v\mid x)}
{1+\lambda\Pr(m_v=1\mid x)}.
\end{aligned}
\end{equation}
The approximation is exact when $Z$ is constant given $x$.
Unlike L2, whose optimum is the conditional mean
$\mathbb{E}[y_v\mid x]$, W4 introduces a shift determined
by the conditional covariance between mask membership
and target intensity.
If $R$, the fit $(a,b)$, and the threshold are held fixed,
\equationpair{eq:resid}{eq:mask} make $m_v$ a non-decreasing
function of $y_v$, implying
$\operatorname{Cov}(m_v,y_v\mid x)\geq0$.
Under these assumptions, the weighted optimum is not
below the conditional mean, and the two coincide when
the covariance is zero (e.g., when membership of $M$
is determined by $x$).
In practice, the fit and threshold also depend on $y$,
so the covariance need not be positive at every voxel.
Whether this prediction holds for finite models and
finite training data is examined in
\sectionref{sec:res-ablation}.

For example, if a voxel enhances with probability 0.3
($y_v=1.0$, inside $M$) and otherwise remains at
$y_v=0.2$ (outside $M$), the L2 optimum is 0.44,
whereas \equationref{eq:estimand} gives
$(0.7\times0.2+0.3\times5\times1.0)/
(0.7+0.3\times5)\approx0.75$.
Thus, under uncertainty, L2 averages the two outcomes
and attenuates the additional signal, whereas W4 can
shift the prediction towards the brighter outcome.
Under the stated assumptions, positive covariance
predicts lower expected squared error on selected voxels
at the cost of higher unweighted expected squared error
at those voxel locations.

\paragraph{Training and evaluation setup.}
We evaluate contrast (T1W $\rightarrow$ T1CE), modality
(MRI $\rightarrow$ CT), and sequence translation
(T1W $\rightarrow$ FLAIR).
Contrast translation uses in-house NTUH data
(2161/269/244 scans from 1991/250/223 patients;
IRB 202403019RINA).
Modality translation uses SynthRAD2023 Task~1 brain and
pelvis (144/18/18 each) \citep{thummerer2023synthrad}
and SynthRAD2025 Task~1 head and neck, thorax, and abdomen
(411/50/52; one shared model) \citep{thummerer2025synthrad}.
Sequence translation uses MICCAI WMH 2017
(54/6/110; two unseen test scanners) \citep{kuijf2019wmh}.
All splits (training/validation/test) are patient-level
and centre-stratified for SynthRAD.
For SynthRAD and WMH, voxels outside the respective
preprocessing masks are set to $-1$.
Med-DDPM \citep{dorjsembe2024conditional},
VolDiT \citep{seyfarth2026voldit}, and
JiR \citep{mei2026timematters} use their official
implementations, adapted where needed.
All translation methods share the same splits, evaluation
code, and fixed random seeds (42 by default), without
using test cases for training or model selection.

W4 uses $\mathcal{L}_2$ for the first third of training
and $\mathcal{L}_W$ ($\lambda=4$;
\equationref{eq:loss}) thereafter, retaining the full
training state across stages.
We use Adam with a batch size of one whole volume,
gradient-norm clipping at 1, EMA decay of 0.999,
and a learning rate of $10^{-4}$ with 1000-step linear
warm-up and cosine decay to zero.
Training lasts 120k/60k/15k steps for NTUH/SynthRAD2023
brain/remaining datasets, with cosine decay over the
final 20k/10k/3k steps, respectively.
Inference uses the final EMA weights without checkpoint
selection and requires a single forward pass, followed
by clipping to $[-1,1]$ and removal of padding.
Neither $M$ nor the target image is used at inference.
Image fidelity is assessed using MAE, PSNR, (MS-)SSIM,
and task-specific regional metrics, and distributional
similarity using FID and MMD$^2$.

\paragraph{Downstream evaluation.}
Anatomical consistency is measured by Dice between
automatic segmentations of real and synthetic CT using
CTseg \citep{brudfors2020ctseg} for brain and
TotalSegmentator \citep{wasserthal2023totalsegmentator}
for pelvis, rather than against manual annotations.
For white matter lesion segmentation, nnU-Net
\citep{isensee2021nnunet} trained on real FLAIR is
applied directly to synthetic FLAIR and evaluated
against reference annotations using WMH challenge
metrics, with lesion volume agreement assessed by
Bland--Altman analysis and ICC(3,1).
For tumour segmentation, nnU-Net is trained with
synthetic T1CE and evaluated on real T1CE under two
protocols: A, a 260/120/120 split repeated three times
(training cases seen by the generative models);
and B, patient-grouped five-fold cross-validation on
120 cases unseen by all generative models.
Both compare synthetic-only, half-real/half-synthetic,
and all-real-plus-all-synthetic training sets.
Further implementation, evaluation, and statistical
details are given in \appendixref{app:details}.
\section{Results}

\subsection{Image similarity.}\label{sec:res-image}
\begin{figure}[!htbp]
\centering
\includegraphics[width=\linewidth]{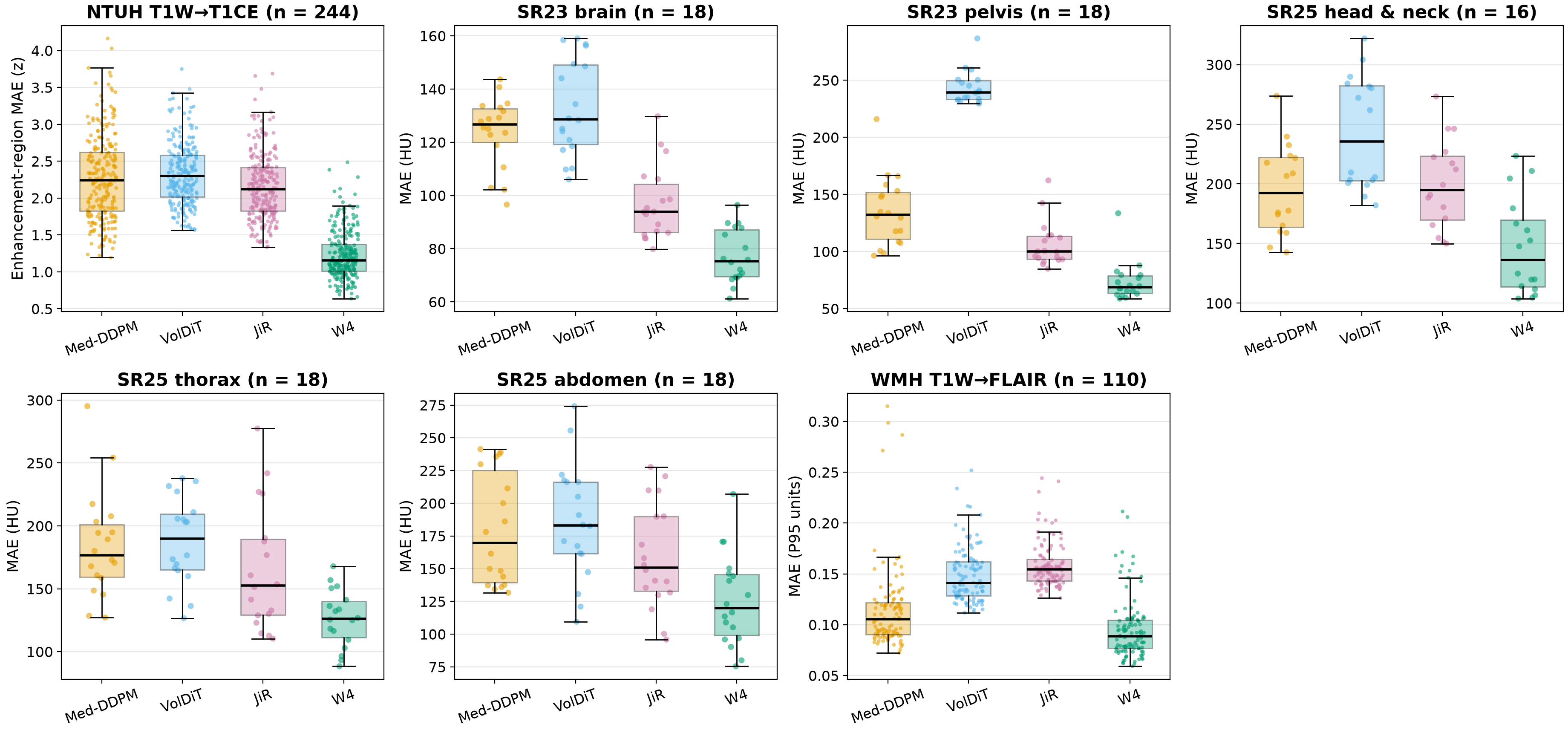}
\caption{Per-case error on each test set (one point per case). CT: MAE in HU; NTUH: enhancement-region MAE; WMH: MAE ($P_{95}$ units).}\label{fig:percase}
\end{figure}

W4 achieved the best value on every metric in all seven test sets, and every comparison with W4 gave $p<0.003$ (\tableref{tab:main}). The largest gain is in the NTUH enhancement region (MAE 1.232 vs.\ 2.155 for JiR); this region is defined in the same way as the weighted region of W4, whereas the annotation-based downstream results (\sectionref{sec:res-downstream}) do not depend on this definition. Moreover, W4 had a lower per-case error than every baseline in at least 90\% of the cases (\figureref{fig:percase}).
\begin{table}[!htbp]
\centering
\caption{Image similarity on all test sets (mean $\pm$ SD; bold: best). Paired Wilcoxon against W4: $p<0.001$ for every baseline value except JiR PSNR on SR23 brain ($p<0.01$). $n$: number of test cases (scans for NTUH). SR23/SR25: SynthRAD2023/2025; MAE in HU for SR23/SR25; PSNR in dB.}\label{tab:main}
\small
\renewcommand{\arraystretch}{1.09}
\setlength{\tabcolsep}{4.7pt}
  \begin{adjustbox}{max width=\linewidth}
  \begin{tabular}{@{}llrrrr@{}}
  \toprule
  Task ($n$) & Metric & \multicolumn{1}{c}{Med-DDPM} & \multicolumn{1}{c}{VolDiT} & \multicolumn{1}{c}{JiR} & \multicolumn{1}{c@{}}{W4} \\
  \midrule
  \multirow{5}{*}{\shortstack[l]{NTUH\\(244)}} & z-MAE $\downarrow$ & 0.344$\pm$0.110 & 0.365$\pm$0.065 & 0.390$\pm$0.079 & \textbf{0.263$\pm$0.074} \\
   & PSNR $\uparrow$ & 25.081$\pm$2.012 & 23.999$\pm$1.210 & 24.005$\pm$1.388 & \textbf{27.177$\pm$1.755} \\
   & MS-SSIM $\uparrow$ & 0.924$\pm$0.056 & 0.917$\pm$0.038 & 0.902$\pm$0.048 & \textbf{0.954$\pm$0.032} \\
   & Enh.\ MAE $\downarrow$ & 2.280$\pm$0.574 & 2.328$\pm$0.415 & 2.155$\pm$0.441 & \textbf{1.232$\pm$0.325} \\
   & Proxy Dice $\uparrow$ & 0.627$\pm$0.073 & 0.531$\pm$0.063 & 0.545$\pm$0.081 & \textbf{0.718$\pm$0.062} \\
  \midrule
  \multirow{3}{*}{\shortstack[l]{SR23\\brain\\(18)}} & MAE $\downarrow$ & 123.956$\pm$13.196 & 133.100$\pm$18.230 & 97.000$\pm$13.830 & \textbf{77.220$\pm$10.065} \\
   & PSNR $\uparrow$ & 25.592$\pm$0.997 & 23.964$\pm$1.008 & 26.775$\pm$1.279 & \textbf{27.343$\pm$1.121} \\
   & SSIM $\uparrow$ & 0.774$\pm$0.045 & 0.734$\pm$0.040 & 0.830$\pm$0.027 & \textbf{0.861$\pm$0.023} \\
  \midrule
  \multirow{3}{*}{\shortstack[l]{SR23\\pelvis\\(18)}} & MAE $\downarrow$ & 135.197$\pm$30.529 & 243.419$\pm$14.415 & 106.258$\pm$19.763 & \textbf{73.549$\pm$17.126} \\
   & PSNR $\uparrow$ & 24.887$\pm$1.349 & 22.484$\pm$0.670 & 26.338$\pm$1.421 & \textbf{28.798$\pm$1.553} \\
   & SSIM $\uparrow$ & 0.745$\pm$0.044 & 0.697$\pm$0.035 & 0.769$\pm$0.039 & \textbf{0.840$\pm$0.041} \\
  \midrule
  \multirow{3}{*}{\shortstack[l]{SR25\\HN\\(16)}} & MAE $\downarrow$ & 195.342$\pm$37.920 & 243.040$\pm$47.543 & 199.711$\pm$37.323 & \textbf{146.985$\pm$40.392} \\
   & PSNR $\uparrow$ & 21.804$\pm$1.641 & 21.525$\pm$1.478 & 21.971$\pm$1.589 & \textbf{24.383$\pm$2.237} \\
   & SSIM $\uparrow$ & 0.599$\pm$0.077 & 0.586$\pm$0.076 & 0.589$\pm$0.061 & \textbf{0.715$\pm$0.082} \\
  \midrule
  \multirow{3}{*}{\shortstack[l]{SR25\\thorax\\(18)}} & MAE $\downarrow$ & 184.271$\pm$42.310 & 187.566$\pm$34.975 & 165.885$\pm$49.613 & \textbf{126.263$\pm$22.665} \\
   & PSNR $\uparrow$ & 23.356$\pm$1.821 & 23.695$\pm$1.276 & 24.449$\pm$2.159 & \textbf{25.865$\pm$1.523} \\
   & SSIM $\uparrow$ & 0.644$\pm$0.080 & 0.643$\pm$0.076 & 0.650$\pm$0.087 & \textbf{0.728$\pm$0.061} \\
  \midrule
  \multirow{3}{*}{\shortstack[l]{SR25\\abdomen\\(18)}} & MAE $\downarrow$ & 179.970$\pm$42.753 & 185.192$\pm$44.403 & 159.388$\pm$40.354 & \textbf{125.854$\pm$34.975} \\
   & PSNR $\uparrow$ & 22.857$\pm$2.233 & 23.267$\pm$1.883 & 24.140$\pm$2.229 & \textbf{25.505$\pm$2.290} \\
   & SSIM $\uparrow$ & 0.661$\pm$0.086 & 0.660$\pm$0.083 & 0.666$\pm$0.075 & \textbf{0.734$\pm$0.073} \\
  \midrule
  \multirow{3}{*}{\shortstack[l]{WMH\\(110)}} & MAE $\downarrow$ & 0.115$\pm$0.041 & 0.149$\pm$0.027 & 0.159$\pm$0.022 & \textbf{0.095$\pm$0.030} \\
   & PSNR $\uparrow$ & 25.529$\pm$2.237 & 23.171$\pm$1.230 & 22.930$\pm$1.007 & \textbf{27.078$\pm$2.311} \\
   & SSIM $\uparrow$ & 0.705$\pm$0.099 & 0.529$\pm$0.065 & 0.569$\pm$0.059 & \textbf{0.765$\pm$0.088} \\
  \bottomrule
  \end{tabular}
  \end{adjustbox}
\end{table}

\begin{figure}[p]
\centering
\includegraphics[width=\linewidth,height=0.83\textheight,keepaspectratio]{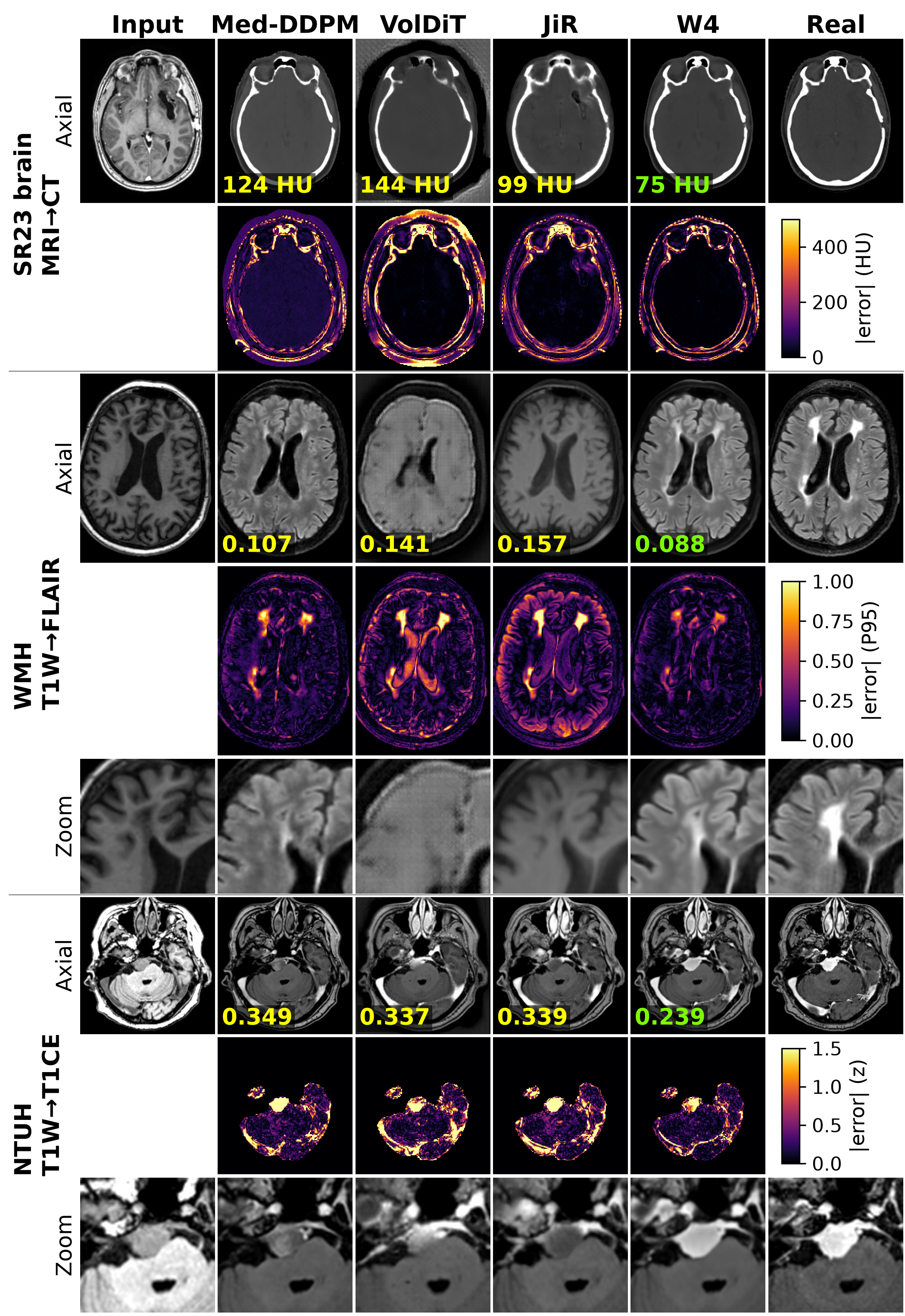}
\caption{Median test cases for three synthesis tasks, with absolute error maps and zoomed regions for WMH and NTUH. Numbers indicate whole-volume MAE (HU for CT, $P_{95}$-normalised units for WMH, and z-score units for NTUH), with W4 in green.}\label{fig:qual}
\end{figure}
\subsection{Qualitative comparison.}
On the median cases (\figureref{fig:qual}), W4 reproduces bone and lesions most faithfully of the four methods, although its images are smoother than the real ones: it gives the most continuous skull and cervical alignment, and only W4 synthesises both the periventricular hyperintensities on FLAIR and a homogeneously enhancing tumour on T1CE.

\subsection{Distribution distance.}
In the Med3D \citep{chen2019med3d} feature space, W4 has the lowest FID and MMD$^2$ in all five groups (\appendixref{app:extra}). With only 18 cases per SynthRAD2023 group, FID is unstable there, and the ranking is more informative than the values.

\subsection{Downstream tasks.}\label{sec:res-downstream}
W4 led every task that relies on synthetic images alone (\tableref{tab:downstream}): anatomical consistency, mostly through bone; WMH lesion segmentation (Dice 0.513 vs.\ at most 0.357); and tumour segmentation (0.540 vs.\ at most 0.379). When real images were added to training, the four methods differed by less than 0.05.

\begin{table}[!htbp]
\centering
\caption{Downstream segmentation performance (mean $\pm$ SD; bold: best synthesis method).
SR23: SynthRAD2023 (18 cases per region);
WMH: MICCAI WMH 2017;
NTUH: tumour segmentation (120 unseen cases, five-fold cross-validation).
S: synthetic only; R/S: half real, half synthetic;
R+S: all real plus synthetic.
F1: lesion-wise F1.
Real: real-image reference, shared across NTUH rows.}\label{tab:downstream}
\small
\renewcommand{\arraystretch}{1.16}
\setlength{\tabcolsep}{4.5pt}
  
  \begin{adjustbox}{max width=\linewidth}
  \begin{tabular}{@{}llrrrrr@{}}
  \toprule
  Task & Metric
  & \multicolumn{1}{c}{Med-DDPM}
  & \multicolumn{1}{c}{VolDiT}
  & \multicolumn{1}{c}{JiR}
  & \multicolumn{1}{c}{W4}
  & \multicolumn{1}{c@{}}{Real} \\
  \midrule
  SR23 brain & Dice $\uparrow$
  & 0.812$\pm$0.023
  & 0.668$\pm$0.026
  & 0.771$\pm$0.031
  & \textbf{0.835$\pm$0.022}
  & \multicolumn{1}{c@{}}{--} \\
  \addlinespace[2pt]
  SR23 pelvis & Dice $\uparrow$
  & 0.785$\pm$0.072
  & 0.395$\pm$0.089
  & 0.539$\pm$0.138
  & \textbf{0.790$\pm$0.076}
  & \multicolumn{1}{c@{}}{--} \\
  \addlinespace[2pt]
  \multirow{2}{*}{WMH (110)} & Dice $\uparrow$
  & 0.357$\pm$0.197
  & 0.029$\pm$0.034
  & 0.002$\pm$0.008
  & \textbf{0.513$\pm$0.228}
  & 0.793$\pm$0.106 \\
  \addlinespace[2pt]
   & F1 $\uparrow$
  & 0.228$\pm$0.112
  & 0.070$\pm$0.054
  & 0.010$\pm$0.026
  & \textbf{0.359$\pm$0.136}
  & 0.777$\pm$0.089 \\
  \addlinespace[2pt]
  NTUH (S) & Dice $\uparrow$
  & 0.087$\pm$0.167
  & 0.269$\pm$0.280
  & 0.379$\pm$0.292
  & \textbf{0.540$\pm$0.302}
  & \multirow{3}{*}{0.645$\pm$0.271} \\
  \addlinespace[2pt]
  NTUH (R/S) & Dice $\uparrow$
  & \textbf{0.637$\pm$0.272}
  & 0.618$\pm$0.264
  & 0.622$\pm$0.266
  & 0.620$\pm$0.272
  & \\
  \addlinespace[2pt]
  NTUH (R+S) & Dice $\uparrow$
  & \textbf{0.642$\pm$0.258}
  & 0.631$\pm$0.266
  & 0.596$\pm$0.272
  & 0.597$\pm$0.274
  & \\
  \bottomrule
  \end{tabular}
  \end{adjustbox}
\end{table}

\subsection{Ablation: effect of region weighting.}\label{sec:res-ablation}
As predicted by \equationref{eq:estimand}, weighting lowered the error in the targeted region at a small cost in global PSNR (\tableref{tab:abl}): the NTUH enhancement-region MAE fell from 1.397 to 1.232 ($p<0.001$) and the WMH lesion MAE from 0.173 to 0.150, consistently over three seeds. Positive residuals were better than absolute residuals (0.150 vs.\ 0.161), and dropping the two-stage schedule did not differ significantly ($p=0.079$). The brightest 2\% gave a similar lesion MAE (0.151); because this region is also determined by $y$, \equationref{eq:estimand} applies to it as well, so a similar result is expected.
\begin{table}[!htbp]
\centering
\caption{Ablation results (mean $\pm$ SD; NTUH test set;
  WMH seed 42, one A100).
  MAE/SSIM/Reg.\ MAE denote z-MAE/MS-SSIM/enhancement-region
  MAE for NTUH and MAE/SSIM/lesion MAE for WMH.
  PSNR is in dB.
  Wt: weighting; Res: residual region; Pos: positive only;
  2-st: two-stage.
  Variants: A, no weighting; B, brightest 2\%;
  C, absolute residual; D, no two-stage.
  See \appendixref{app:extra}.}\label{tab:abl}
\small
\setlength{\tabcolsep}{4.5pt}
  \renewcommand{\arraystretch}{1.37}
  \begin{adjustbox}{max width=\linewidth}
  \begin{tabular}{@{}ccccccrrrr@{}}
  \toprule
  Data & Var. & Wt & Res & Pos & 2-st
  & MAE $\downarrow$ & PSNR $\uparrow$
  & SSIM $\uparrow$ & Reg.\ MAE $\downarrow$ \\
  \midrule
  \multirow{2}{*}{\rotatebox[origin=c]{90}{NTUH}}
   & L2 & \xmark & -- & -- & --
   & $0.264\!\pm\!0.072$
   & \textbf{\boldmath$27.270\!\pm\!1.750$}
   & \textbf{\boldmath$0.955\!\pm\!0.031$}
   & $1.397\!\pm\!0.368$ \\
   \addlinespace[2pt]
   & \textbf{W4} & \cmark & \cmark & \cmark & \cmark
   & \textbf{\boldmath$0.263\!\pm\!0.074$}
   & $27.180\!\pm\!1.760$
   & $0.954\!\pm\!0.032$
   & \textbf{\boldmath$1.232\!\pm\!0.325$} \\
  \midrule
  \multirow{5}{*}{\rotatebox[origin=c]{90}{WMH}}
   & \textbf{W4} & \cmark & \cmark & \cmark & \cmark
   & $0.093\!\pm\!0.024$
   & $27.230\!\pm\!2.110$
   & $0.770\!\pm\!0.084$
   & \textbf{\boldmath$0.150\!\pm\!0.087$} \\
   \addlinespace[2pt]
   & A & \xmark & -- & -- & --
   & \textbf{\boldmath$0.090\!\pm\!0.023$}
   & \textbf{\boldmath$27.470\!\pm\!2.060$}
   & \textbf{\boldmath$0.776\!\pm\!0.077$}
   & $0.173\!\pm\!0.093$ \\
   \addlinespace[2pt]
   & B & \cmark & \xmark & -- & \cmark
   & $0.092\!\pm\!0.022$
   & $27.300\!\pm\!2.000$
   & $0.772\!\pm\!0.077$
   & $0.151\!\pm\!0.084$ \\
   \addlinespace[2pt]
   & C & \cmark & \cmark & \xmark & \cmark
   & $0.094\!\pm\!0.027$
   & $27.150\!\pm\!2.200$
   & $0.768\!\pm\!0.082$
   & $0.161\!\pm\!0.092$ \\
   \addlinespace[2pt]
   & D & \cmark & \cmark & \cmark & \xmark
   & $0.094\!\pm\!0.025$
   & $27.120\!\pm\!2.140$
   & $0.769\!\pm\!0.078$
   & $0.157\!\pm\!0.081$ \\
  \bottomrule
  \end{tabular}
  \end{adjustbox}
\end{table}

\subsection{Computational cost.}\label{sec:res-cost}
W4 needs 0.59\,s per WMH case on an H200, about 230 times less than Med-DDPM with multi-step sampling (137.8\,s), whereas the one-step methods VolDiT and JiR are faster still (0.16 and 0.04\,s). One training epoch takes 11.2\,s for W4, 11.0\,s for Med-DDPM, 5.1\,s for VolDiT, and 18.8\,s for JiR. W4 has the same number of parameters as Med-DDPM (39.8M), about 38\% of JiR (\appendixref{app:extra}).
\section{Discussion}
This study asked whether, for paired and registered 3D image translation, a regression model with a single forward pass can outperform generative models. For the three baselines and the paired, registered tasks we evaluated, the answer is yes. Across three types of translation and seven test sets, W4 outperformed three recently proposed generative baselines on every image metric, and the margin was even larger in downstream segmentation when the synthetic images were used on their own (\tableref{tab:downstream}). The comparison with Med-DDPM gives the most direct evidence. The two models share the same backbone and the same 39.8M parameters and differ mainly in the training objective and the inference procedure, yet W4 reduced the inference time from 137.8\,s to 0.59\,s (\sectionref{sec:res-cost}) while giving the lowest error of the four methods. A plausible explanation is how strongly the source image constrains the target in paired, registered data: when most of the target is already determined by the source, a regression model needs no random sampling at inference and avoids errors that sampling can introduce.

As \equationref{eq:estimand} predicts, region weighting pushes predictions towards the brighter side, lowering the error in the targeted region at a small cost in PSNR (\tableref{tab:abl}). Our conclusions are limited in several respects. (1) Every baseline had to be adapted to our tasks, and no other regression baseline was included. (2) The MRI-to-CT tasks have no unweighted control, and in the WMH ablation the two-stage schedule and the residual-based region showed no advantage over their simpler alternatives. (3) W4 lost its advantage on an unseen Philips scanner (\appendixref{app:extra}). (4) Contrast synthesis has not been validated on an external dataset. Future work will add other regression baselines and unweighted MRI-to-CT controls to separate the effects of architecture and loss.

\section{Conclusion}
We presented W4, a full-volume 3D regression model trained with region weights derived automatically from the data, and compared it with three diffusion and flow models on contrast, modality, and sequence translation under identical splits and evaluation. W4 achieved the best image metrics on every task and led the baselines in downstream segmentation with synthetic images, with a single forward pass and no more parameters than any baseline. Its behaviour on markedly different scanners and its clinical utility require external validation.

\pdfbookmark[1]{Acknowledgments}{acknowledgments}
\section*{Acknowledgments}
{This work was supported in part by the National Science and Technology Council of Taiwan under Grant 114-2314-B-002-135-MY3. We thank NVIDIA for GPU hardware, and the organisers of the SynthRAD2023, SynthRAD2025, and MICCAI WMH Segmentation challenges for making their data publicly available. The authors declare no conflicts of interest.}

\pdfbookmark[1]{References}{references}
\bibliographystyle{plainnat}
\bibliography{refs}

\appendix
\renewcommand{\thesection}{\Alph{section}}
\makeatletter
\renewcommand{\@seccntformat}[1]{Appendix~\csname the#1\endcsname.\quad}
\makeatother

\section{Weighted regions of W4}\label{app:weight}
\begin{figure}[!htbp]
\centering
\includegraphics[width=.965\linewidth]{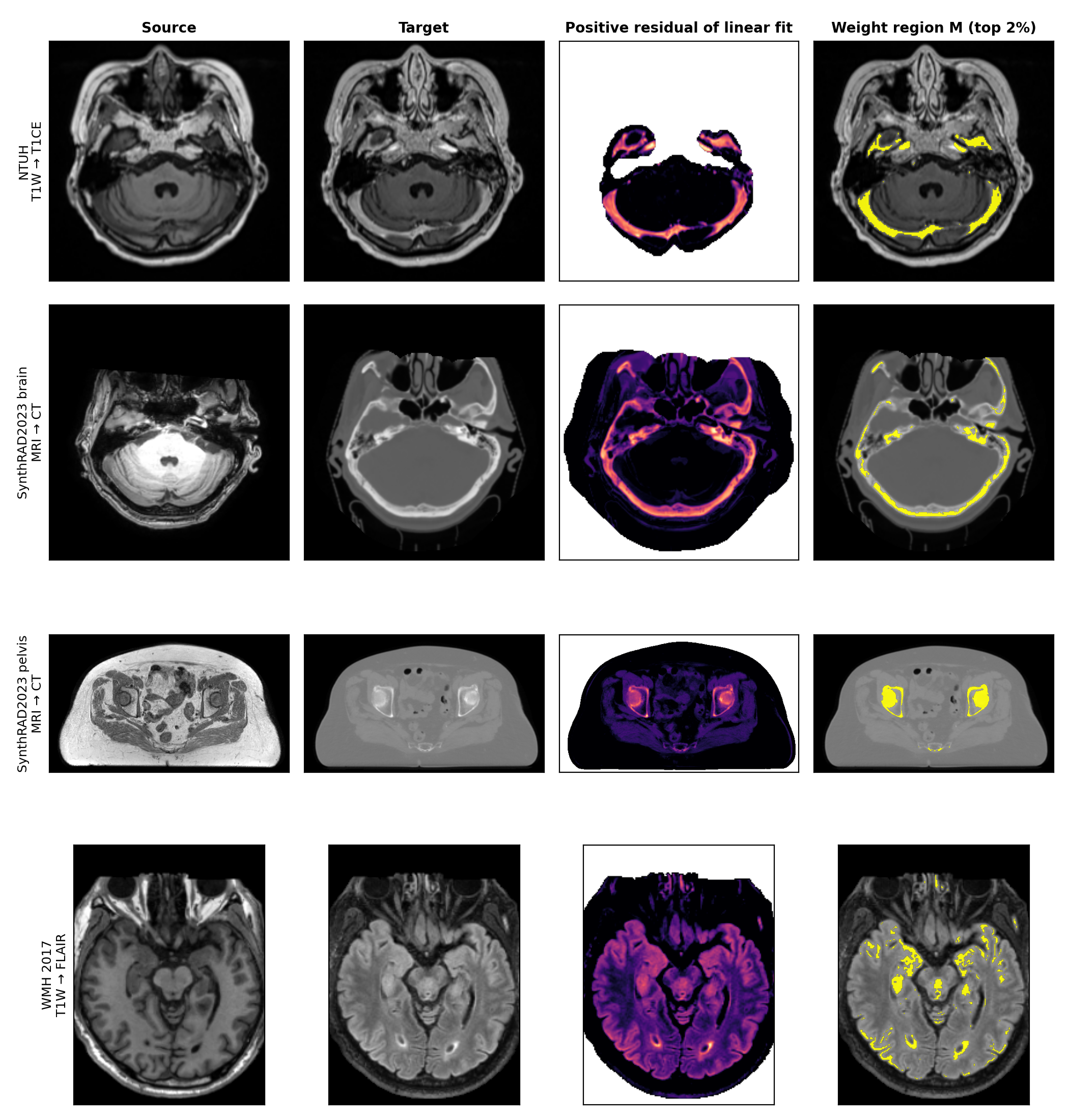}
\caption{Weighted region $M$ for one training case per task. Left to right: source, target, positive residual of the linear fit, and $M$ (top 2\%, yellow).}\label{fig:weight}
\end{figure}
\clearpage
\section{Preprocessing and baseline details}\label{app:details}
\begin{table}[!htbp]
\centering
\caption{Datasets. Counts are training/validation/test. NTUH counts are scans (patients in parentheses); the NTUH test set consists of scans with tumour annotations. $^{\dagger}$Head and neck 125/15/16, thorax 146/18/18, abdomen 140/17/18. WMH: two validation cases per centre.}\label{tab:data}
\small
\begin{adjustbox}{max width=\linewidth}
  \begin{tabular}{@{}l>{\raggedright\arraybackslash}p{0.30\linewidth}l>{\raggedright\arraybackslash}p{0.27\linewidth}@{}}
  \toprule
  Task & Dataset & Source $\rightarrow$ target & Train / val / test \\
  \midrule
  Contrast & In-house brain (NTUH) & T1W $\rightarrow$ T1CE & 2161 (1991) / 269 (250) / 244 (223) \\
  Modality & SynthRAD2023 Task 1 brain, pelvis & MRI $\rightarrow$ CT & 144 / 18 / 18 each \\
  Modality & SynthRAD2025 Task 1 HN, thorax, abdomen & MRI $\rightarrow$ CT & 411 / 50 / 52$^{\dagger}$ \\
  Sequence & MICCAI WMH 2017 & T1W $\rightarrow$ FLAIR & 54 / 6 / 110 \\
  \bottomrule
  \end{tabular}
  \end{adjustbox}
\end{table}

\paragraph{Preprocessing.}
\begin{itemize}
\item \textbf{NTUH.} Registered T1W/T1CE pairs were resampled to 1\,mm isotropic resolution on a $224^3$ grid aligned to the head centroid and vertex, then cropped to a fixed $192\times192\times176$ box. Each modality was z-scored using the mean and standard deviation within a T1W Otsu head mask, and $z \in [-3, 7]$ was mapped linearly to $[-1, 1]$. Skull stripping was not applied.
\item \textbf{SynthRAD2023/2025.} Each case was cropped to the bounding box of the official body mask with a 4-voxel margin in each direction (within the image bounds), and voxels outside the mask were set to the background value $-1$. No resampling was applied; the native voxel spacing was kept (SynthRAD2023 brain $1\times1\times1$\,mm, pelvis $1\times1\times2.5$\,mm, SynthRAD2025 $1\times1\times3$\,mm). At loading time, each axis was padded with background at the end to a multiple of 16. CT was clipped to $[-1024, 3000]$\,HU and mapped linearly to $[-1, 1]$; MRI was mapped from the 0.5th--99.5th percentiles within the mask to $[-1, 1]$.
\item \textbf{WMH.} Images were resampled to 1\,mm in-plane (3\,mm slices kept). The head mask was computed from T1 only (T1 $> 0.1\times P_{95}$, largest connected component, holes filled), so no target information is used at test time. Cropping and padding followed SynthRAD. T1 was mapped from the 0.5th--99.5th percentiles to $[-1, 1]$; FLAIR was divided by its $P_{95}$ within the mask, clipped to $[0, 3]$, and mapped to $[-1, 1]$ (the brightest training lesions reach about $2.24\times P_{95}$ and are not clipped).
\end{itemize}
\paragraph{Downstream protocols.} (i) Anatomical consistency: Dice between segmentations of real and synthetic CT by CTseg (brain tissues) and TotalSegmentator (pelvic bones and bladder). (ii) White matter lesion segmentation: an nnU-Net trained only on real FLAIR is applied to synthetic FLAIR and scored with the challenge metrics; lesion volumes on synthetic and real FLAIR are compared by ICC(3,1). (iii) Tumour segmentation: nnU-Net trained on synthetic T1CE and tested on real T1CE, either with 120 cases unseen by all generative models and patient-grouped five-fold cross-validation (protocol B) or with a 260/120/120 split repeated three times (protocol A).
\paragraph{Distribution distance.} MMD$^2$ uses a paired unbiased U-statistic (same-case terms excluded from the cross term) with a Gaussian kernel whose bandwidth is the median pairwise distance of the pooled features; uncertainty is the bootstrap SD over 1000 case resamples.
\paragraph{Baselines.}
\begin{itemize}
\item \textbf{Med-DDPM} \citep{dorjsembe2024conditional}: a conditional 3D DDPM sharing the U-Net backbone of W4. To avoid the global intensity shift that arises when sampling from pure noise, sampling starts at $t^{*}=225$ from a source-to-target intensity mapping fitted on training data (a linear mapping for NTUH and an isotonic mapping for SynthRAD and WMH); predictions average 5 samples per case on NTUH and use 1 sample on the public datasets. On the pelvis and SynthRAD2025, full-volume training exceeded the 80\,GB GPU memory, so Med-DDPM was trained on random patches.
\item \textbf{VolDiT} \citep{seyfarth2026voldit}: three modifications were needed to apply it to our tasks. (i) We removed the CT-specific data loading (clipping to $[-1000, 1000]$\,HU and per-image min--max scaling), which would override our intensity normalisation. (ii) The first stage was changed from an 8-channel VQ-GAN to a 16-channel continuous KL autoencoder, because the VQ codebook collapsed on our data. (iii) In the original TGCA conditioning module, the time gate and scale parameters follow a LayerNorm without learnable parameters, so the strength of the conditioning injection cannot be learned, and in preliminary experiments the condition had no measurable effect on the loss; we therefore concatenated the source image with the latent along the channel dimension. The autoencoder and DiT were retrained on the training data of each task, followed by endpoint fine-tuning of the final time step (30k iterations for SynthRAD2023 brain and NTUH, 15k for the other tasks); inference uses a single step.
\item \textbf{JiR} \citep{mei2026timematters}: the official implementation (bidirectional flow, $x$-prediction, one-step sampling), trained on the training split of each task with the same input size as the other methods; the checkpoint was selected by validation MSE following the JiR paper.
\end{itemize}

\section{Additional results}\label{app:extra}
\begin{figure}[!t]
\centering
\includegraphics[width=\linewidth]{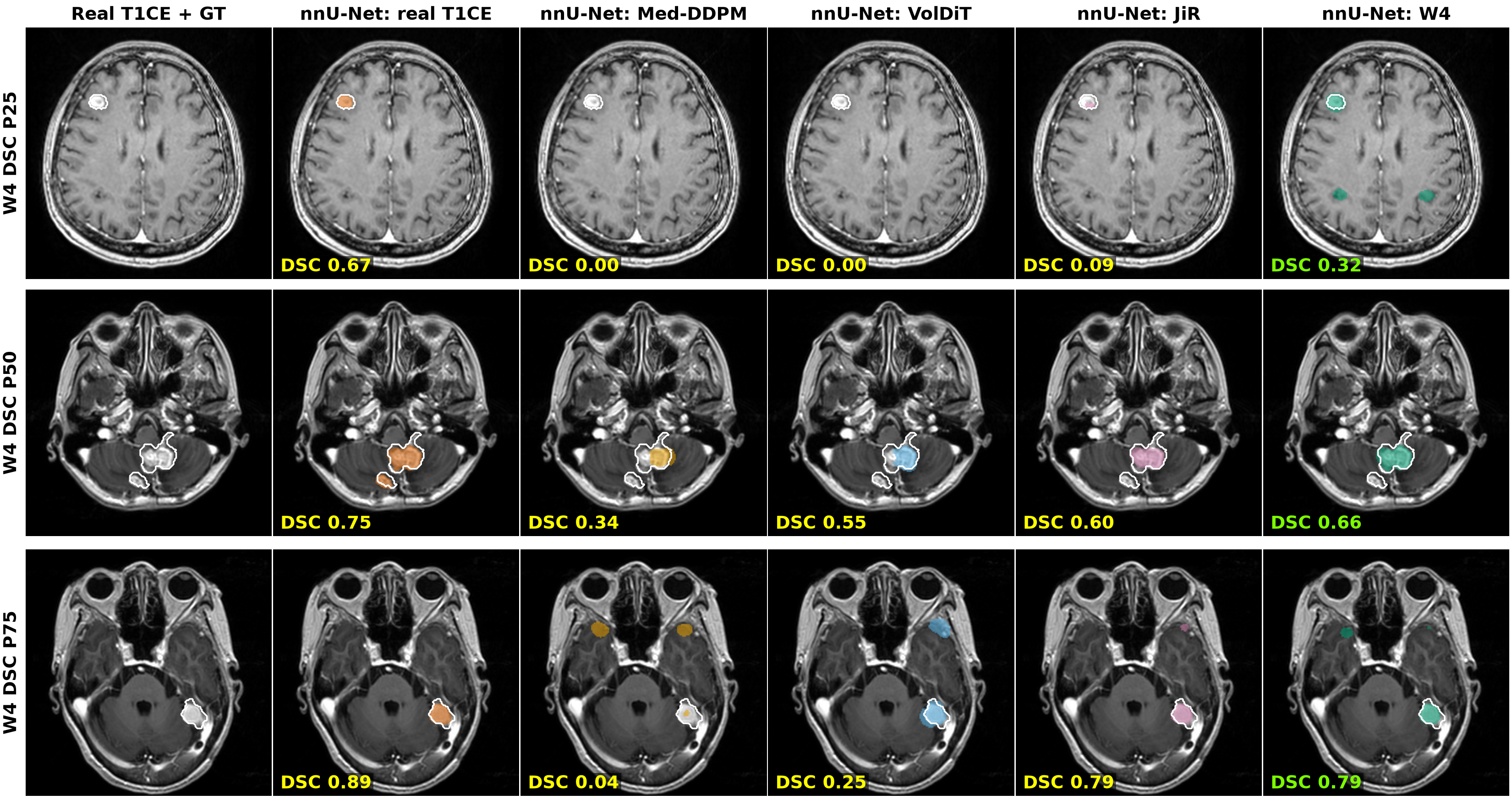}
\caption{Tumour segmentation trained only on synthetic T1CE (protocol B) at the 25th, 50th, and 75th percentiles of the W4 Dice. White contour: manual annotation; colour: prediction; number: Dice. Column 2: trained on real T1CE.}\label{fig:tumorseg}
\end{figure}

\emph{Setup details.} The SynthRAD splits are 80/10/10, stratified by centre with seed 42. Distribution distances use the 2048-dimensional Med3D \citep{chen2019med3d} features, and the SynthRAD2025 metrics are computed as in SynthRAD2023. \emph{Image similarity.} Outside WMH, W4 had a lower error than every baseline in at least 94\% of the test cases, and on WMH in 90.0--98.2\%. No single baseline ranked second across the MRI-to-CT regions, and VolDiT reached 243\,HU in the pelvis. Each SynthRAD test set holds only 16--18 cases, so the power of a single test set is limited. \emph{Downstream tasks.} The lead of W4 in anatomical consistency comes mostly from bone (brain bone 0.903 vs.\ 0.803--0.871; sacrum 0.827 vs.\ 0.175--0.790), whereas Med-DDPM is slightly higher for grey matter and bladder. The lesion volumes of W4 agreed with those on real FLAIR with an ICC of 0.89 (Med-DDPM 0.47), although W4 underestimates large lesions (mean bias $-3.0$\,mL). In synthetic-only tumour segmentation (protocol A: 0.605 vs.\ 0.223--0.420), the remaining gap of W4 to real images is $-0.105$ [95\% CI $-0.140$, $-0.070$] in protocol B (examples in \figureref{fig:tumorseg}). On WMH, W4 also led at every training centre and on the unseen GE 1.5T scanner; on the unseen Philips scanner its image error was no longer the lowest, and its lesion Dice, although still the highest, was only 0.178 against 0.771 on real FLAIR. \emph{Ablation.} The WMH lesion-MAE reduction by weighting held in all three seeds (about 11\% on average, $p<0.001$ each; \tableref{tab:abl-wmh-full}), and positive versus absolute residuals gave $p<0.001$. With the brightest 2\%, one of the three seeds gave a significantly lower lesion MAE than W4 ($-0.0024$, $p=0.022$). C and D used one seed, and a change of GPU alone moved the lesion MAE by 0.011, so these two results are preliminary. On the SynthRAD2023 brain, the validation MSE of W4 was lowest early in the L2 stage (step 8000) and ended about 20\% higher at step 60{,}000, so the brain results may underestimate W4.

\begin{table}[!htbp]
\centering
\caption{Computational cost on WMH (NVIDIA H200). Inference: mean per test case. Training: wall-clock time of one epoch (54 updates at batch size 1; VolDiT: autoencoder 4.0\,s plus DiT 1.0\,s) with each model alone on the GPU, without validation.}\label{tab:cost}
\small
\setlength{\tabcolsep}{6pt}
  \begin{adjustbox}{max width=\linewidth}
  \begin{tabular}{@{}lccccc@{}}
  \toprule
  Method & \shortstack{Network\\evaluations} & Parameters & \shortstack{Inference\\(s)} & \shortstack{Peak memory\\(GiB)} & \shortstack{Training,\\1 epoch (s)} \\
  \midrule
  Med-DDPM & 226 (from $t^{*}=225$) & 39.8M & 137.8 & 7.64 & 11.0 \\
  VolDiT & 1 & 129.3M & 0.16 & 1.76 & 5.1 \\
  JiR & 1 & 105.7M & 0.04 & 5.17 & 18.8 \\
  W4 & 1 & 39.8M & 0.59 & 5.59 & 11.2 \\
  \bottomrule
  \end{tabular}
  \end{adjustbox}
\end{table}

\begin{table}[!htbp]
\centering
\caption{Weighting ablation on NTUH, full results (same network and training length). Asterisks denote paired Wilcoxon tests against W4.}\label{tab:abl-ntuh}
\small
\setlength{\tabcolsep}{3.9pt}
  \begin{adjustbox}{max width=\linewidth}
  \begin{tabular}{@{}lccccc@{}}
  \toprule
  Method & z-MAE $\downarrow$ & \shortstack{PSNR\\(dB) $\uparrow$} & \shortstack{MS-SSIM\\$\uparrow$} & \shortstack{Enh.\\MAE $\downarrow$} & \shortstack{Proxy\\Dice $\uparrow$} \\
  \midrule
  L2 & 0.264 $\pm$ 0.072\ppv & 27.27 $\pm$ 1.75\ppv & 0.9551 $\pm$ 0.0309 & 1.397 $\pm$ 0.368\pppv & 0.709 $\pm$ 0.063\pppv \\
  W4 & 0.263 $\pm$ 0.074 & 27.18 $\pm$ 1.76 & 0.9543 $\pm$ 0.0318 & \textbf{1.232 $\pm$ 0.325} & \textbf{0.718 $\pm$ 0.062} \\
  \bottomrule
  \end{tabular}
  \end{adjustbox}
\end{table}

\begin{table}[!htbp]
\centering
\caption{FID and MMD$^2$ of Med3D features (both $\times10^3$). Lower values indicate a synthetic distribution closer to the real one; $\pm$ is the bootstrap SD; bold marks the best method. In some groups the bootstrap SD of MMD$^2$ exceeds the value itself (e.g.\ Med-DDPM on WMH, $0.19\pm0.81$), and differences in MMD$^2$ between methods are uncertain in these groups.}\label{tab:fid}
\small
\setlength{\tabcolsep}{6.2pt}
  \begin{adjustbox}{max width=\linewidth}
  \begin{tabular}{@{}llcccc@{}}
  \toprule
  Task ($n$) & Metric & Med-DDPM & VolDiT & JiR & W4 \\
  \midrule
  \multirow{2}{*}{\shortstack[l]{NTUH\\(244)}} & FID & 2.00 $\pm$ 0.20 & 0.33 $\pm$ 0.07 & 0.68 $\pm$ 0.11 & \textbf{0.04 $\pm$ 0.01} \\
   & MMD$^2$ & 84.70 $\pm$ 10.67 & 9.68 $\pm$ 1.93 & 29.71 $\pm$ 5.60 & \textbf{0.81 $\pm$ 0.68} \\
  \multirow{2}{*}{\shortstack[l]{SR23 brain\\(18)}} & FID & 0.46 $\pm$ 0.10 & 0.49 $\pm$ 0.10 & 0.95 $\pm$ 0.19 & \textbf{0.07 $\pm$ 0.03} \\
   & MMD$^2$ & 4.03 $\pm$ 2.99 & 3.81 $\pm$ 2.78 & 7.33 $\pm$ 5.39 & \textbf{0.07 $\pm$ 0.39} \\
  \multirow{2}{*}{\shortstack[l]{SR23 pelvis\\(18)}} & FID & 1.92 $\pm$ 0.33 & 13.70 $\pm$ 2.19 & 0.82 $\pm$ 0.09 & \textbf{0.38 $\pm$ 0.07} \\
   & MMD$^2$ & 1.56 $\pm$ 2.60 & 10.72 $\pm$ 9.58 & 0.66 $\pm$ 0.94 & \textbf{0.19 $\pm$ 0.26} \\
  \multirow{2}{*}{\shortstack[l]{SR25 HN+thorax+abd.\\(52)}} & FID & 2.70 $\pm$ 0.56 & 2.42 $\pm$ 0.61 & 1.33 $\pm$ 0.44 & \textbf{0.69 $\pm$ 0.13} \\
   & MMD$^2$ & 0.97 $\pm$ 0.40 & 0.80 $\pm$ 0.29 & 0.39 $\pm$ 0.19 & \textbf{0.26 $\pm$ 0.10} \\
  \multirow{2}{*}{\shortstack[l]{WMH\\(110)}} & FID & 1.32 $\pm$ 0.20 & 3.48 $\pm$ 0.42 & 4.44 $\pm$ 0.41 & \textbf{0.15 $\pm$ 0.04} \\
   & MMD$^2$ & 0.19 $\pm$ 0.81 & 0.69 $\pm$ 1.37 & 0.90 $\pm$ 2.54 & \textbf{0.03 $\pm$ 0.05} \\
  \bottomrule
  \end{tabular}
  \end{adjustbox}
\end{table}

\begin{table}[!htbp]
\centering
\caption{WMH component ablation, all seeds (110 test cases). Per-seed rows: mean $\pm$ SD over the test cases; the three summary rows: mean $\pm$ SD over seeds. $\Delta$ is the lesion MAE of the variant minus that of W4 with the same seed, with the $p$-value of a paired Wilcoxon test over the 110 cases. This is an exploratory analysis; each seed is tested separately, seeds and cases are not pooled, and no multiple-comparison correction is applied. For seed 42, all variants except D continue from the same L2 stage (first 5000 steps); seeds 43 and 44 each retrain the L2 stage. Training C and D with a single seed was decided after seeing test results. The last row is the W4 model of the main tables: it uses the same code, package versions, data, arguments, and L2 starting point as A100 seed~42, and only the weighted stage was trained on a different GPU. Re-running inference and evaluation of this model on the A100 reproduced every per-case lesion MAE to within 0.0002, so the difference between the two runs arises from numerical differences in training of the weighted stage, not from the evaluation pipeline.}\label{tab:abl-wmh-full}
\normalsize
\setlength{\tabcolsep}{10pt}
\renewcommand{\arraystretch}{1.13}
  \begin{adjustbox}{max width=\linewidth}
  \begin{tabular}{@{}llrrrrr@{}}
  \toprule
  Variant
  & \multicolumn{1}{c}{Seed}
  & \multicolumn{1}{c}{MAE $\downarrow$}
  & \multicolumn{1}{c}{\shortstack{PSNR\\(dB) $\uparrow$}}
  & \multicolumn{1}{c}{SSIM $\uparrow$}
  & \multicolumn{1}{c}{\shortstack{Lesion\\MAE $\downarrow$}}
  & \multicolumn{1}{c@{}}{\shortstack{$\Delta$ lesion\\MAE ($p$)}} \\
  \midrule
  \multirow{3}{*}{W4} & 42
  & \shortstack[r]{0.093\\$\pm$ 0.024}
  & \shortstack[r]{27.230\\$\pm$ 2.110}
  & \shortstack[r]{0.770\\$\pm$ 0.084}
  & \shortstack[r]{0.150\\$\pm$ 0.087}
  & -- \\
   & 43
  & \shortstack[r]{0.094\\$\pm$ 0.026}
  & \shortstack[r]{27.140\\$\pm$ 2.040}
  & \shortstack[r]{0.769\\$\pm$ 0.076}
  & \shortstack[r]{0.160\\$\pm$ 0.084}
  & -- \\
   & 44
  & \shortstack[r]{0.093\\$\pm$ 0.023}
  & \shortstack[r]{27.170\\$\pm$ 2.050}
  & \shortstack[r]{0.770\\$\pm$ 0.078}
  & \shortstack[r]{0.161\\$\pm$ 0.088}
  & -- \\
  \midrule
  \multirow{3}{*}{\shortstack[l]{A: no\\weighting}} & 42
  & \shortstack[r]{0.090\\$\pm$ 0.023}
  & \shortstack[r]{27.470\\$\pm$ 2.060}
  & \shortstack[r]{0.776\\$\pm$ 0.077}
  & \shortstack[r]{0.173\\$\pm$ 0.093}
  & \shortstack[r]{$+0.022$\\($<0.001$)} \\
   & 43
  & \shortstack[r]{0.090\\$\pm$ 0.021}
  & \shortstack[r]{27.450\\$\pm$ 1.960}
  & \shortstack[r]{0.776\\$\pm$ 0.073}
  & \shortstack[r]{0.181\\$\pm$ 0.095}
  & \shortstack[r]{$+0.020$\\($<0.001$)} \\
   & 44
  & \shortstack[r]{0.091\\$\pm$ 0.023}
  & \shortstack[r]{27.400\\$\pm$ 2.050}
  & \shortstack[r]{0.775\\$\pm$ 0.078}
  & \shortstack[r]{0.177\\$\pm$ 0.094}
  & \shortstack[r]{$+0.016$\\($<0.001$)} \\
  \midrule
  \multirow{3}{*}{\shortstack[l]{B: bright-\\est 2\%}} & 42
  & \shortstack[r]{0.092\\$\pm$ 0.022}
  & \shortstack[r]{27.300\\$\pm$ 2.000}
  & \shortstack[r]{0.772\\$\pm$ 0.077}
  & \shortstack[r]{0.151\\$\pm$ 0.084}
  & \shortstack[r]{$+0.000$\\(0.880)} \\
   & 43
  & \shortstack[r]{0.093\\$\pm$ 0.021}
  & \shortstack[r]{27.190\\$\pm$ 1.890}
  & \shortstack[r]{0.768\\$\pm$ 0.071}
  & \shortstack[r]{0.157\\$\pm$ 0.080}
  & \shortstack[r]{$-0.003$\\(0.660)} \\
   & 44
  & \shortstack[r]{0.093\\$\pm$ 0.024}
  & \shortstack[r]{27.200\\$\pm$ 2.080}
  & \shortstack[r]{0.773\\$\pm$ 0.077}
  & \shortstack[r]{0.158\\$\pm$ 0.088}
  & \shortstack[r]{$-0.002$\\(0.022)} \\
  \midrule
  C: abs.\ residual & 42
  & \shortstack[r]{0.094\\$\pm$ 0.027}
  & \shortstack[r]{27.150\\$\pm$ 2.200}
  & \shortstack[r]{0.768\\$\pm$ 0.082}
  & \shortstack[r]{0.161\\$\pm$ 0.092}
  & \shortstack[r]{$+0.011$\\($<0.001$)} \\
  D: no two-stage & 42
  & \shortstack[r]{0.094\\$\pm$ 0.025}
  & \shortstack[r]{27.120\\$\pm$ 2.140}
  & \shortstack[r]{0.769\\$\pm$ 0.078}
  & \shortstack[r]{0.157\\$\pm$ 0.081}
  & \shortstack[r]{$+0.006$\\(0.079)} \\
  \midrule
  W4 & \shortstack[r]{}
  & \shortstack[r]{0.093\\$\pm$ 0.001}
  & \shortstack[r]{27.180\\$\pm$ 0.040}
  & \shortstack[r]{0.769\\$\pm$ 0.001}
  & \shortstack[r]{0.157\\$\pm$ 0.006}
  & \\
  A & \shortstack[r]{}
  & \shortstack[r]{0.090\\$\pm$ 0.000}
  & \shortstack[r]{27.440\\$\pm$ 0.040}
  & \shortstack[r]{0.776\\$\pm$ 0.001}
  & \shortstack[r]{0.177\\$\pm$ 0.004}
  & \\
  B & \shortstack[r]{}
  & \shortstack[r]{0.093\\$\pm$ 0.001}
  & \shortstack[r]{27.230\\$\pm$ 0.060}
  & \shortstack[r]{0.771\\$\pm$ 0.003}
  & \shortstack[r]{0.155\\$\pm$ 0.004}
  & \\
  \midrule
  W4 (H200) & 42
  & \shortstack[r]{0.095\\$\pm$ 0.030}
  & \shortstack[r]{27.080\\$\pm$ 2.310}
  & \shortstack[r]{0.765\\$\pm$ 0.088}
  & \shortstack[r]{0.161\\$\pm$ 0.095}
  & \\
  \bottomrule
  \end{tabular}
  \end{adjustbox}
\end{table}

\clearpage

\section{Known issues of the baselines and additional checks}\label{app:issues}
\begin{itemize}
\item \textbf{VolDiT.} Our three modifications are described in \appendixref{app:details}. One known issue remains: the KL autoencoder decodes ``mean plus random sample'' during training but only the mean at inference; background voxels have a large variance, so decoding only the mean maps the background to about $-0.45$ (grey) instead of $-1$ (air). This explains the grey background in \figureref{fig:qual}. Voxels outside the mask are set to $-1$ for the distribution metrics, which are therefore unaffected; the issue affects errors in background regions but not the evaluation of organ structures within the body mask.
\item \textbf{Med-DDPM.} Sampling starts at $t^{*}=225$ from an intensity-mapping initialisation to avoid the global intensity shift of sampling from pure noise. For the MRI-to-CT tasks, the initialisation maps the background outside the body mask to a grey value instead of air (about $-850$\,HU instead of $-1024$\,HU); all image metrics are computed within the body mask.
\item \textbf{JiR.} The official code and official one-step sampling were used, with checkpoint selection on the validation set (the other methods use the final step), which favours JiR. Because JiR performed particularly poorly on WMH (lesion Dice 0.002), we checked four points. (1) The training length equals that of W4 (278 epochs), and the best validation checkpoint occurs at epoch 224, late in training, so the model is not undertrained. (2) The output of our inference code matches that of the official JiR \texttt{validation\_step}. (3) On the six validation cases, evaluated with the same code, JiR also has the worst MAE of the four methods (0.153; W4 0.081, Med-DDPM 0.103, VolDiT 0.140), close to its test-set value (0.159), so the problem is not specific to the test set. (4) The FLAIR synthesised by JiR retains the contrast of the input T1 (\figureref{fig:qual}), with a lesion contrast of only about 40\% of that of real FLAIR. We conjecture that, for sequence translation with large contrast changes, the output of a one-step flow model tends to remain close to the source image; this conjecture has not been tested.
\end{itemize}

\end{document}